\documentclass[10pt,twocolumn,letterpaper]{article}

\usepackage[pagenumbers]{cvpr}

\usepackage{multirow}
\usepackage{colortbl}
\definecolor{oursrow}{rgb}{0.92,0.96,1.0}

\usepackage{microtype}

\definecolor{cvprblue}{rgb}{0.21,0.49,0.74}
\usepackage[pagebackref,breaklinks,colorlinks,allcolors=cvprblue]{hyperref}

\def\confName{CVPR}
\def\confYear{2027}

\title{Token-Efficient Agent Skill Evolution via Adaptive Experience Selection and Empirical Convergence}

\author{%
    Wenzhe Zhang\textsuperscript{1,2,}\thanks{Equal contribution.}\quad
    Jiaxin Qi\textsuperscript{1,}\footnotemark[1]\quad
    Jiaying Li\textsuperscript{3}\quad
    Baisheng Lai\textsuperscript{1}\quad
    Jianqiang Huang\textsuperscript{1}\\[3pt]
    {\normalsize \textsuperscript{1}Computer Network Information Center (CNIC) of the Chinese Academy of Sciences (CAS)}\\
    {\normalsize \textsuperscript{2}Dalian University of Technology}\\
    {\normalsize \textsuperscript{3}Durham University}%
}

\begin{document}
\maketitle
\begin{abstract}
Skill evolution effectively enhances foundation model agents by distilling execution feedback from target tasks into reusable operational rules.
However, existing optimizers incur substantial token costs as they process training examples over multiple batches or epochs.
We trace this overhead to sample redundancy from untargeted, repeated rollouts and process redundancy from continual revision and validation.
To address these issues, we propose Skill Evolution with Selection and Empirical Convergence (Skill-SEC), a token-efficient closed-loop framework.
Given a training set, Skill-SEC uses the current Skill and repair history to infer uncovered failure modes before execution and prioritize tasks that test them.
It accepts edits when execution evidence supports their transferability and triggers termination once fresh-task outcomes under an unchanged Skill reach empirical stability, avoiding recurrent validation.
Across four benchmarks and five foundation models, Skill-SEC achieves performance comparable to strong iterative optimizers, with median reductions in evolution token use of $35.7\times$ relative to SkillOpt and $20.7\times$ relative to SkillOpt-Lite.
\end{abstract}

\section{Introduction}
\label{sec:intro}

Skill-guided foundation model agents, which steer frozen models using editable textual instructions and tool-use conventions, have demonstrated strong performance across diverse benchmarks~\cite{DBLP:journals/tmlr/WangX0MXZFA24,DBLP:conf/iclr/ZhangHUMHKRWJLT26}.
Building on these capabilities, performing Skill evolution on target tasks further enhances agent performance by adapting the Skill from real task experience~\cite{DBLP:conf/nips/ShinnCGNY23,DBLP:journals/corr/abs-2603-25158,DBLP:journals/corr/abs-2605-23904,DBLP:journals/corr/abs-2607-03451}.
Concretely, the agent executes training tasks under the current Skill and collects execution feedback such as interaction traces, error messages, and evaluation outcomes.
An optimizer uses this feedback to identify why a task failed, then edits the Skill text directly to turn lessons from that execution into operational rules the agent can reuse on subsequent tasks.

However, acquiring such rules through existing iterative Skill optimizers incurs substantial token costs~\cite{DBLP:conf/iclr/AgrawalTSZKOSSR26,DBLP:journals/corr/abs-2605-23904,DBLP:journals/corr/abs-2607-03451}.
Because converting raw task failures into generalizable textual instructions requires repeated trial and verification, these optimizers typically roll out training tasks sample by sample across multiple batches or epochs, collect execution feedback to continually rewrite the Skill, and recurrently evaluate candidate revisions on a validation split to gate updates.
As a result, token expenditure during the evolution process often far exceeds runtime inference costs, which indicates a critical issue in practice, yet it has long been overlooked.
For instance, on OfficeQA~\cite{DBLP:journals/corr/abs-2603-08655} with Qwen3.8-Flash, evolving a single Skill with SkillOpt~\cite{DBLP:journals/corr/abs-2605-23904} consumes $77.4\text{M}$ tokens, compared to test-time evaluation across the entire test split, which requires only $12.6\text{M}$ tokens.
Moreover, Skill evolution is not a one-time process.
Because agents must repeatedly re-evolve Skills whenever target tasks, tool interfaces, or backbone models change, this recurring adaptation overhead compounds quickly, making the token efficiency of evolution essential to address.

\begin{figure}[t!]
  \centering
  \includegraphics[width=\linewidth]{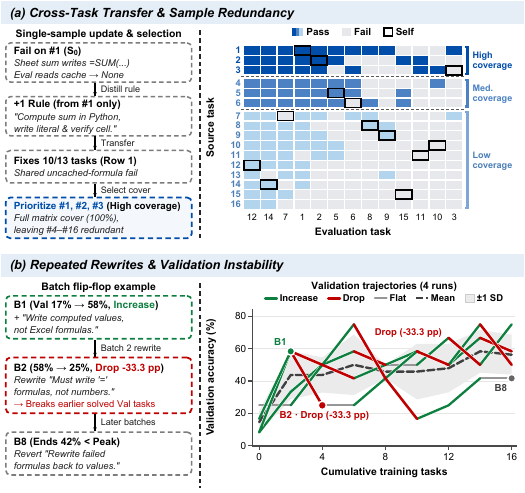}
  \caption{Probes on SpreadsheetBench~\cite{DBLP:conf/nips/MaZZYZZLW024}. (a) Task~\#1 trace and matrix, where blue shades rank source coverage and black frames mark Self cells. (b) Batch flip-flop trace and four validation runs.}
  \label{fig:motivation}
  \label{fig:mot_trajectories}
\end{figure}

Our SpreadsheetBench probes illustrate two forms of redundancy in Skill evolution, \emph{sample redundancy} and \emph{process redundancy}.
Sample redundancy arises because a rule distilled from a single failure often generalizes to unseen tasks with shared operational semantics, making unselective rollouts on already resolved tasks unproductive.
To measure this overlap, we independently revised the same initial Skill from each source failure and evaluated every resulting Skill on the same target tasks.
In Figure~\ref{fig:motivation}(a) on SpreadsheetBench~\cite{DBLP:conf/nips/MaZZYZZLW024}, the rule distilled from task~\#1 for computing cached cell values repairs $76.9\%$ of the 13 targets repaired by at least one update.
Across the displayed source--target pairs excluding self-evaluations, the repair rate is $45.6\%$, and the updates from tasks~\#1--\#3 ($18.8\%$ of sources) together cover all 13 targets.
In parallel, process redundancy emerges because fixed schedules continue rewriting the shared Skill to accommodate isolated or conflicting local failures, which can overturn previously effective rules and destabilize overall performance.
In the trace in Figure~\ref{fig:motivation}(b), batch B2 replaced the computed-value rule from B1 with a strict formula requirement, and validation accuracy fell by $33.3$ percentage points.
Each run started from the same Skill, processed the same training tasks in shuffled batches, and evaluated each checkpoint once on the same validation set.
Across the four runs shown, validation accuracy fell after $34.4\%$ of batch updates, and three runs finished below their own peak.

To resolve both sources of overhead, we propose Skill Evolution with Selection and Empirical Convergence (Skill-SEC), a token-efficient closed-loop framework that prioritizes informative tasks by Skill state and halts upon two-window outcome stability.
First, we observe that each transferable update dynamically expands the capability boundary of the current Skill, meaning that task informativeness is not static but depends on what weaknesses remain unresolved under the evolving Skill.
Guided by this principle, during targeted selection Skill-SEC uses the current Skill and its repair history to propose specific failure hypotheses, filters them for falsifiability before execution, and prioritizes tasks that can test the surviving hypotheses.
Second, a fixed schedule continues to revise the Skill even when recent updates yield little further improvement, and later edits can undo earlier gains.
Guided by this observation, Skill-SEC uses execution evidence to assess proposed edits and tracks fresh-task outcomes across two adjacent windows, resetting both after each applied edit.
Skill-SEC stops when the observed failure rates stabilize across these windows under the same Skill.

We evaluate Skill-SEC across four benchmarks spanning spreadsheet, visual document, enterprise document, and search tasks with five foundation models.
Across these settings, it achieves test performance comparable to SkillOpt and SkillOpt-Lite while reducing effective evolution tokens by median factors of $35.7\times$ and $20.7\times$.
Extensive ablations further confirm the effectiveness of our selection and convergence designs.

Our contributions are threefold.
\begin{itemize}
  \item We highlight the substantial, overlooked token cost of Skill evolution and characterize its causes through empirical probes, attributing adaptation overhead to Skill-dependent sample redundancy and process redundancy.
  \item We propose Skill-SEC, a token-efficient closed-loop framework that pairs Skill-conditioned experience selection with empirical convergence control based on the stability of task outcomes across two adjacent windows.
  \item We demonstrate across four benchmarks and five foundation models that Skill-SEC matches strong iterative optimizers at median token savings of $35.7\times$ and $20.7\times$, supported by evolution dynamics and ablations of selection, contrastive updating, and stopping.
\end{itemize}

\section{Related Work}
\label{sec:related_work}

\paragraph{Skill and Prompt Evolution.}
Prompt optimizers search over candidate instructions~\cite{DBLP:conf/iclr/ZhouMHPPCB23,DBLP:conf/iclr/Yang0LLLZC24}, revise them from execution feedback~\cite{DBLP:conf/emnlp/PryzantI0L0023,DBLP:journals/nature/YuksekgonulBBLLHGZ25,DBLP:conf/iclr/AgrawalTSZKOSSR26,DBLP:conf/iclr/WangLW0LZJXH24}, or tune instructions and demonstrations jointly~\cite{DBLP:journals/corr/abs-2310-03714,DBLP:conf/emnlp/Opsahl-OngRPBPZ24}.
Agents retain experience as reflections and workflows~\cite{DBLP:conf/nips/ShinnCGNY23,DBLP:conf/aaai/Zhao0XLLH24,pmlr-v267-wang25bx}, compile it into manuals or playbooks~\cite{DBLP:conf/nips/0001LYYL024,DBLP:conf/eacl/SuzgunYBJZ26,DBLP:conf/iclr/ZhangHUMHKRWJLT26}, and derive rules for later tasks from past mistakes~\cite{DBLP:conf/emnlp/YangLL23,DBLP:conf/icml/ZhangMGZMYT024,DBLP:conf/nips/FuKKSLBL24,DBLP:conf/iclr/OuyangYHCJWHLDT26}.
Recent work formalizes and benchmarks procedural Skills~\cite{DBLP:journals/corr/abs-2602-20867,DBLP:journals/corr/abs-2602-12670}, extracts them from trajectories~\cite{DBLP:journals/corr/abs-2601-22758,DBLP:journals/corr/abs-2603-25158,DBLP:journals/corr/abs-2603-01145,DBLP:conf/sigir/LiuLLHLQ26,DBLP:journals/corr/abs-2606-01311}, and refines them over successive training batches~\cite{DBLP:journals/corr/abs-2605-23904,DBLP:journals/corr/abs-2607-03451}.
Generated Skills can also cause regressions~\cite{DBLP:journals/corr/abs-2608-11888,DBLP:journals/corr/abs-2605-23899}.
To assess revisions, methods compare execution outcomes~\cite{DBLP:journals/corr/abs-2606-13317,DBLP:journals/corr/abs-2605-10999}, generate independent checks~\cite{DBLP:journals/corr/abs-2604-01687}, or trace successful outcomes to the procedures that produced them~\cite{DBLP:conf/emnlp/LiuYJTXLl26}.
Skill-SEC targets the cost of gathering this experience, achieving test performance comparable to strong iterative optimizers with fewer evolution tokens.

\begin{figure*}[t!]
  \centering
  \includegraphics[width=\textwidth]{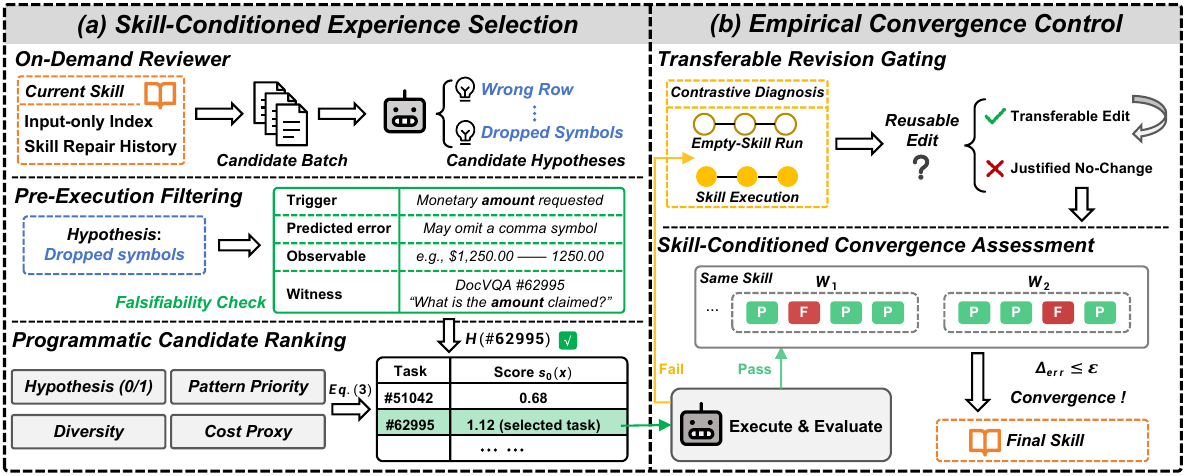}
  \caption{Overview of Skill Evolution with Selection and Empirical Convergence (Skill-SEC). In Skill-conditioned experience selection (a), the reviewer proposes failure hypotheses from the current Skill, input-only index, and repair history, and the selector uses Eq.~\eqref{eq:selection_score} to rank valid hypotheses ($H=1$) and choose among eligible tasks ($H=0$). In empirical convergence control (b), failures (\texttt{Fail}) route into transferable revision gating against a verified empty-Skill run when available, whereas passes (\texttt{Pass}) and justified no-change outcomes accumulate observations under the same Skill across trailing windows $W(1)$ and $W(2)$ until convergence assessment evaluates $\Delta_{\mathrm{err}}$ and outputs the final Skill. Shown scores and window outcomes are schematic, with exact formulations given in Eqs.~\eqref{eq:selection_components}--\eqref{eq:convergence_criterion}.}
  \label{fig:framework}
\end{figure*}

\paragraph{Experience Selection and Convergence in Agents.}
At inference time, agents can use successful trajectories as demonstrations~\cite{DBLP:conf/nips/SarukkaiXF25}, and DICE selects such trajectories at each reasoning step~\cite{DBLP:conf/kdd/WangWXYRMY26}.
For training, EDGE selects examples by guideline effectiveness~\cite{DBLP:conf/ijcai/ZhangXLZ25}, while Zhang et al.~\cite{zhang2026learning} select representative tasks and compare different orderings by difficulty.
Prompt optimizers allocate a limited evaluation budget among candidate prompts~\cite{DBLP:conf/nips/ShiYCLYS24}, select examples that distinguish those candidates~\cite{DBLP:journals/corr/abs-2604-11328}, or use performance across prompt revisions to choose examples for the next edit~\cite{DBLP:journals/corr/abs-2606-11459}.
Skill optimizers use iteration budgets to bound training~\cite{DBLP:journals/corr/abs-2605-23904} and validation or acceptance gates to decide which updates to retain~\cite{DBLP:journals/corr/abs-2607-03451,DBLP:journals/corr/abs-2608-05810,DBLP:journals/corr/abs-2609-36043}.
Other stopping rules limit reasoning within a query~\cite{DBLP:journals/corr/abs-2606-27009} or apply sequential tests to rollout histories~\cite{DBLP:journals/corr/abs-2610-04756}.
Prior work has largely studied task selection and stopping separately, leaving open how to reduce both redundant rollouts and low-yield revisions during Skill evolution.
Skill-SEC addresses both sources of cost through adaptive experience selection and empirical convergence, using fewer evolution tokens while achieving test performance comparable to iterative baselines.

\section{Method}
\label{sec:method}

\subsection{Problem Setup}
\label{sec:method_overview}

A Skill is a set of editable natural-language instructions that steer a frozen foundation model $M$ without updating its weights.
Let $S_i$ denote the Skill after $i \in \{0, 1, \ldots\}$ text edits, with initial Skill $S_0$.
Given an execution harness $h$, a task $x$, and $S_i$, executing $x$ yields a trajectory $\tau$ and a binary pass score $r$ according to
\begin{equation}
  (\tau, r) = h(M, x, S_i), \qquad r \in \{0, 1\}.
  \label{eq:skill_execution}
\end{equation}

Given a training set $D_{\mathrm{tr}}$, an initial Skill $S_0$, a frozen model $M$, and a harness $h$, Skill-SEC initializes the unexecuted pool $\mathcal{U} = D_{\mathrm{tr}}$ and adapts the Skill over new-task steps $t = 1, 2, \ldots$ while $\mathcal{U} \neq \varnothing$.
At each step $t$, Skill-SEC invokes a dynamic selection operator to draw one unexecuted task $x_t \in \mathcal{U}$, runs $(\tau, r_t) = h(M, x_t, S_i)$ via Eq.~\eqref{eq:skill_execution}, applies a gated edit when execution evidence supports a transferable rule update, and outputs the frozen final Skill $S_{\mathrm{final}} = S_i$ upon termination.
Our goal is to obtain a high-performing $S_{\mathrm{final}}$ while minimizing evolution token consumption over $D_{\mathrm{tr}}$.
Figure~\ref{fig:framework} and Algorithms~\ref{alg:skill_sec}--\ref{alg:skill_select} present the overall architecture, where Section~\ref{sec:method_selection} details Skill-conditioned selection (\textsc{SelectTask}) and Section~\ref{sec:method_convergence} develops revision gating and empirical convergence control.

\newcounter{skillsecalg}
\begin{figure*}[t!]
\centering
\begin{minipage}[t]{0.482\textwidth}
\refstepcounter{skillsecalg}\label{alg:skill_sec}
\footnotesize\raggedright
\hrule height 0.8pt\vspace{3pt}
\textbf{Algorithm \theskillsecalg}\quad Skill-SEC Closed-Loop Evolution\par\vspace{2.5pt}
\hrule height 0.4pt\vspace{2.5pt}
\textbf{Inputs}\enspace $D_{\mathrm{tr}}, S_0, M, h$\qquad\textbf{Output}\enspace $S_{\mathrm{final}}$\qquad\textbf{Hyperparams}\enspace $k, \epsilon$\par\vspace{2.5pt}
\hrule height 0.4pt\vspace{2.5pt}
\hangindent=1.45em\hangafter=1 \makebox[1.45em][l]{1}Precompute $\ell, \operatorname{sim}$, and initial $\Pi$ over $D_{\mathrm{tr}}$\par
\hangindent=1.45em\hangafter=1 \makebox[1.45em][l]{2}$\mathcal{U} \gets D_{\mathrm{tr}}$, $i \gets 0$, $\mathcal{Q} \gets [\,]$, $\mathcal{V}_0 \gets \varnothing$\par
\hangindent=1.45em\hangafter=1 \makebox[1.45em][l]{3}$(n_p, m_p) \gets (0, 0)\ \forall p \in \Pi$\par
\hangindent=1.45em\hangafter=1 \makebox[1.45em][l]{4}\textbf{for} $t = 1, 2, \ldots$ \textbf{while} $\mathcal{U} \neq \varnothing$ \textbf{do}\par
\hangindent=2.15em\hangafter=1 \makebox[1.45em][l]{5}\hspace*{0.7em}$(x_t, \mathcal{V}_i) \gets \textsc{SelectTask}(t, \mathcal{U}, S_i, \mathcal{V}_i, \Pi)$\quad{\color{black!55}\textit{// Alg.~\ref{alg:skill_select}}}\par
\hangindent=2.15em\hangafter=1 \makebox[1.45em][l]{6}\hspace*{0.7em}$(\tau, r_t) \gets h(M, x_t, S_i)$, $\mathcal{U} \gets \mathcal{U} \setminus \{x_t\}$\par
\hangindent=2.15em\hangafter=1 \makebox[1.45em][l]{7}\hspace*{0.7em}Prune hypotheses tested by $x_t$ from $\mathcal{V}_i$\par
\hangindent=2.15em\hangafter=1 \makebox[1.45em][l]{8}\hspace*{0.7em}\textbf{if} $r_t = 0$ \textbf{then} Diagnose $h(M, x_t, \varnothing)$ and try edit\par
\hangindent=2.15em\hangafter=1 \makebox[1.45em][l]{9}\hspace*{0.7em}\textbf{if} $S_i$ updates to $S_{i+1}$ \textbf{then}\par
\hangindent=2.85em\hangafter=1 \makebox[1.45em][l]{10}\hspace*{1.4em}$i \gets i + 1$, $\mathcal{Q} \gets [\,]$, $\mathcal{V}_i \gets \varnothing$, audit $h(M, x_t, S_i)$\par
\hangindent=2.85em\hangafter=1 \makebox[1.45em][l]{11}\hspace*{1.4em}Augment $\Pi$ with edit conditions, $(n_p, m_p) \gets (0, 0)\ \forall p \in \Pi$\par
\hangindent=2.15em\hangafter=1 \makebox[1.45em][l]{12}\hspace*{0.7em}\textbf{else}\par
\hangindent=2.85em\hangafter=1 \makebox[1.45em][l]{13}\hspace*{1.4em}Append $(t, r_t)$ to $\mathcal{Q}$, update $(n_p, m_p)$ for $w(x_t, p) = 1$\par
\hangindent=2.15em\hangafter=1 \makebox[1.45em][l]{14}\hspace*{0.7em}\textbf{end if}\par
\hangindent=2.15em\hangafter=1 \makebox[1.45em][l]{15}\hspace*{0.7em}\textbf{if} $i \ge 1$ and $|\mathcal{Q}| \ge 2k$ \textbf{then}\par
\hangindent=2.85em\hangafter=1 \makebox[1.45em][l]{16}\hspace*{1.4em}Partition trailing $2k$ of $\mathcal{Q}$ into $(W_1, W_2)$\par
\hangindent=2.85em\hangafter=1 \makebox[1.45em][l]{17}\hspace*{1.4em}\textbf{if} Eq.~\eqref{eq:convergence_criterion} holds on $(W_1, W_2)$ \textbf{then return} $S_i$\par
\hangindent=2.15em\hangafter=1 \makebox[1.45em][l]{18}\hspace*{0.7em}\textbf{end if}\par
\hangindent=1.45em\hangafter=1 \makebox[1.45em][l]{19}\textbf{return} $S_i$\par
\end{minipage}\hfill
\begin{minipage}[t]{0.482\textwidth}
\refstepcounter{skillsecalg}\label{alg:skill_select}
\footnotesize\raggedright
\hrule height 0.8pt\vspace{3pt}
\textbf{Algorithm \theskillsecalg}\quad Skill-Conditioned Task Selection\par\vspace{2.5pt}
\hrule height 0.4pt\vspace{2.5pt}
\textbf{Role}\quad Dynamic task-selection subroutine for Algorithm~\ref{alg:skill_sec}\par
\textbf{Scoring}\quad Eqs.~\eqref{eq:selection_components}--\eqref{eq:selection_score} using index $(\ell, \operatorname{sim})$ and $(n_p, m_p)$\par\vspace{2.21pt}
\hrule height 0.4pt\vspace{2.5pt}
\hangindent=1.45em\hangafter=1 \makebox[1.45em][l]{1}\textbf{function} \textsc{SelectTask}($t, \mathcal{U}, S_i, \mathcal{V}_i, \Pi$)\par
\hangindent=2.15em\hangafter=1 \makebox[1.45em][l]{2}\hspace*{0.7em}\textbf{if} $t$ is odd \textbf{then}\par
\hangindent=2.85em\hangafter=1 \makebox[1.45em][l]{3}\hspace*{1.4em}Sample $x_t \sim \operatorname{Uniform}(\mathcal{U})$, \textbf{return} $(x_t, \mathcal{V}_i)$\par
\hangindent=2.15em\hangafter=1 \makebox[1.45em][l]{4}\hspace*{0.7em}\textbf{end if}\par
\hangindent=2.15em\hangafter=1 \makebox[1.45em][l]{5}\hspace*{0.7em}Evaluate $R(x), D(x), C(x)\ \forall x \in \mathcal{U}$ via Eq.~\eqref{eq:selection_components}\par
\hangindent=2.15em\hangafter=1 \makebox[1.45em][l]{6}\hspace*{0.7em}\textbf{if} $\mathcal{V}_i = \varnothing$ \textbf{then}\par
\makebox[1.45em][l]{}\hspace*{1.4em}{\color{black!55}\textit{// Amortized on-demand review}}\par
\hangindent=2.85em\hangafter=1 \makebox[1.45em][l]{7}\hspace*{1.4em}Form batch $\mathcal{B} \subseteq \mathcal{U}$ via Eq.~\eqref{eq:selection_score}\ ($H = 0$) with boundary probe\par
\hangindent=2.85em\hangafter=1 \makebox[1.45em][l]{8}\hspace*{1.4em}Query reviewer on $(S_i, \mathcal{B})$ and compact repair history\par
\hangindent=2.85em\hangafter=1 \makebox[1.45em][l]{9}\hspace*{1.4em}$\mathcal{V}_i \gets$ tasks supporting the top three distinct valid hypotheses\par
\hangindent=2.15em\hangafter=1 \makebox[1.45em][l]{10}\hspace*{0.7em}\textbf{end if}\par
\hangindent=2.15em\hangafter=1 \makebox[1.45em][l]{11}\hspace*{0.7em}\textbf{if} $\mathcal{V}_i \neq \varnothing$ \textbf{then}\par
\hangindent=2.85em\hangafter=1 \makebox[1.45em][l]{12}\hspace*{1.4em}$x_t \gets \arg\max_{x \in \mathcal{V}_i} s_0(x)$\par
\hangindent=2.15em\hangafter=1 \makebox[1.45em][l]{13}\hspace*{0.7em}\textbf{else}\par
\hangindent=2.85em\hangafter=1 \makebox[1.45em][l]{14}\hspace*{1.4em}$x_t \gets \arg\max_{x \in \mathcal{B}} s_0(x)$\par
\hangindent=2.15em\hangafter=1 \makebox[1.45em][l]{15}\hspace*{0.7em}\textbf{end if}\par
\hangindent=2.15em\hangafter=1 \makebox[1.45em][l]{16}\hspace*{0.7em}\textbf{return} $(x_t, \mathcal{V}_i)$\par
\hangindent=1.45em\hangafter=1 \makebox[1.45em][l]{17}\textbf{end function}\par
\end{minipage}\par
\vspace{2.5pt}\nointerlineskip
\hbox to \textwidth{\rule{0.482\textwidth}{0.8pt}\hfil\rule{0.482\textwidth}{0.8pt}}
\nointerlineskip
\begin{minipage}{\textwidth}
\vspace{5pt}\footnotesize
\textbf{Overview of Algorithms~\ref{alg:skill_sec} and~\ref{alg:skill_select}.} \textbf{(Left)} Algorithm~\ref{alg:skill_sec} executes the closed evolution loop over $D_{\mathrm{tr}}$, selecting a task (line~5), running Eq.~\eqref{eq:skill_execution} and pruning tested hypotheses (lines~6--7), gating atomic edits through empty-Skill diagnosis on failures (line~8), resetting stability and pattern counters while logging one audit run upon accepted edits (lines~9--11) or appending unchanged outcomes to $\mathcal{Q}$ (line~13), and halting once two adjacent windows satisfy Eq.~\eqref{eq:convergence_criterion} (lines~15--18). \textbf{(Right)} \textsc{SelectTask} alternates uniform exploration on odd steps (lines~2--3) with Skill-conditioned ranking on even steps, amortizing on-demand falsifiable hypothesis filtering whenever $\mathcal{V}_i$ empties (lines~6--10) before choosing the top candidate in $\mathcal{V}_i$ or falling back to $\mathcal{B}$ under Eq.~\eqref{eq:selection_score} (lines~11--15).\par
\end{minipage}
\end{figure*}

\subsection{Skill-Conditioned Experience Selection}
\label{sec:method_selection}

Each transferable edit shifts the capability boundary of $S_i$, so the informative value of remaining tasks changes dynamically with the current Skill.
Before evolution starts, Skill-SEC builds an offline input-only index over $D_{\mathrm{tr}}$ without model calls, recording instruction lengths $\ell(x)$ with median $\ell_{\mathrm{med}} > 0$, pairwise input similarities $\operatorname{sim}(x, x') \in [0, 1]$, and structural condition patterns $\Pi$ that are later augmented by applicability conditions of accepted edits.
To combine exploration outside indexed features with targeted probing, \textsc{SelectTask} alternates uniform draws from $\mathcal{U}$ on odd steps with the three-stage Skill-conditioned selection pipeline below on even steps.

\paragraph{On-Demand Reviewer.}
Because static features alone cannot anticipate every instruction flaw introduced or exposed under $S_i$, Skill-SEC invokes an on-demand reviewer conditioned on the input-only index, the current Skill $S_i$, and compact repair history.
To amortize review cost, review runs only when the active hypothesis pool $\mathcal{V}_i \subseteq \mathcal{U}$ is empty.
In that case, Skill-SEC retrieves a small candidate batch $\mathcal{B} \subseteq \mathcal{U}$ using the programmatic input-only score introduced below, reserving one boundary-probe slot for an unexecuted task matching the latest repair condition when available, and asks the reviewer to propose hypotheses about how the agent might fail on tasks in $\mathcal{B}$ under the current Skill.

\paragraph{Pre-Execution Filtering.}
To prevent ungrounded speculation from misdirecting selection, pre-execution filtering enforces a four-part falsifiability contract on every proposed hypothesis.
Each retained hypothesis must specify a concrete input trigger, a predicted failure mode, an observable discrepancy, and a supporting subset in $\mathcal{B}$.
Tasks supported by surviving hypotheses form $\mathcal{V}_i \subseteq \mathcal{B} \cap \mathcal{U}$, which persists across subsequent even steps until a supporting task executes or a Skill edit clears prior hypotheses.

\paragraph{Programmatic Candidate Ranking.}
On even steps, \textsc{SelectTask} scores candidates $x \in \mathcal{U}$ using pattern priority $R(x)$, execution novelty $D(x)$, and length proxy $C(x)$.
\begin{equation}
\begin{aligned}
  R(x) &= \max_{p \in \Pi} w(x,p)\,\frac{m_p + 1}{(n_p + 2)\sqrt{1 + n_p}}, \\
  D(x) &= 1 - \max_{x' \in D_{\mathrm{tr}} \setminus \mathcal{U}} \operatorname{sim}(x, x'), \\
  C(x) &= 1 + \min\!\left(1, \frac{\ell(x)}{\ell_{\mathrm{med}}}\right).
\end{aligned}
  \label{eq:selection_components}
\end{equation}
Here $w(x,p) \in \{0, 0.5, 1\}$ marks incompatible, uncertain, and confirmed matches of $x$ to pattern $p \in \Pi$, while $(n_p, m_p)$ count confirmed trials and failures under $S_i$ and reset upon each Skill edit.
By convention, $R(x) = 0$ when $\Pi = \varnothing$, and $D(x) = 1$ before the first execution when $\mathcal{U} = D_{\mathrm{tr}}$.
Mathematically, $(m_p + 1)/(n_p + 2)$ computes a Laplace-smoothed empirical failure rate under a uniform prior, scaled by confidence decay $(1 + n_p)^{-1/2}$ so $R(x)$ favors both recurring unresolved patterns and newly introduced repair conditions with zero trials.
Meanwhile, $D(x)$ implements greedy farthest-first diversity relative to executed tasks $D_{\mathrm{tr}} \setminus \mathcal{U}$, and $C(x) \in [1, 2]$ bounds the influence of overly long instructions.
We score each candidate task $x$ as
\begin{equation}
  s_H(x) = \frac{H + R(x) + D(x)}{C(x)}, \qquad H \in \{0,1\}.
  \label{eq:selection_score}
\end{equation}
The base score $s_0(x)$ guides retrieval for the review batch $\mathcal{B}$.
We rank each valid hypothesis by the highest $s_1(x)$ among its supporting tasks.
Algorithm~\ref{alg:skill_select} selects the task with the highest $s_0(x)$ from $\mathcal{V}_i$ when nonempty, or from $\mathcal{B}$ otherwise.

\subsection{Empirical Convergence Control}
\label{sec:method_convergence}

To eliminate process redundancy from continual rewriting without auxiliary held-out sweeps, Skill-SEC pairs execution-verified revision gating with a two-window empirical stability test.

\paragraph{Transferable Revision Gating.}
A passing task ($r_t = 1$) leaves $S_i$ unchanged.
On failure ($r_t = 0$), Skill-SEC runs one empty-Skill diagnostic rollout $h(M, x_t, \varnothing)$ under training supervision to find a solution to the same task.
Once the diagnostic output passes the benchmark scorer, a separate call to the editor LLM returns a binary authenticity judgment and a brief reason.
The judge checks that spreadsheet scripts compute the result from workbook data and that QA answers have support in the supplied document or snippets.
The editor compares the verified trace with the original failure trace $\tau$ to look for a reusable correction, using $\tau$ alone if either check fails.
When the evidence supports such a correction, the editor issues bounded atomic edits (\texttt{APPEND}, \texttt{REPLACE}, or \texttt{DELETE}).
Otherwise, it keeps $S_i$ and records why the failure warrants no edit (justified no-change).
For passes and justified no-change decisions, Skill-SEC appends the original outcome $(t,r_t)$ to $\mathcal{Q}$ and updates confirmed pattern counts, so a failure still enters the window with $r_t = 0$.
An accepted edit advances $S_i$ to $S_{i+1}$ and resets the queue and pattern counts (Algorithm~\ref{alg:skill_sec}).
Skill-SEC reruns the source task once with $S_{i+1}$ and retains the edit because the source outcome alone cannot establish whether the edit transfers to other tasks.
If the task still fails, Skill-SEC records it as unresolved and resumes selection on fresh tasks.
Failures on new tasks can prompt further edits, and only first attempts under an unchanged Skill enter the stability windows.

\paragraph{Skill-Conditioned Convergence Assessment.}
Convergence assessment activates only after at least one edit ($i \ge 1$) to prevent premature stopping before any rule is learned.
Given an even window size $k$ and tolerance $\epsilon$, reaching $|\mathcal{Q}| \ge 2k$ certifies that $S_i$ has remained unaltered across $2k$ consecutive fresh tasks, yielding two consecutive trailing windows $W_1$ and $W_2$ of size $k$ that each balance $k/2$ odd exploration steps and $k/2$ even Skill-conditioned steps.
Defining the window failure rate $\operatorname{err}(W) = \frac{1}{k}\sum_{(t', r) \in W}(1 - r)$, Skill-SEC applies the two-window stopping criterion
\begin{equation}
  \Delta_{\mathrm{err}} = \bigl|\operatorname{err}(W_2) - \operatorname{err}(W_1)\bigr| \le \epsilon,
  \label{eq:convergence_criterion}
\end{equation}
equivalently requiring $|k\,\operatorname{err}(W_2) - k\,\operatorname{err}(W_1)| \le \lfloor k\epsilon \rfloor$ in discrete failure counts.
At the default $k=4$ and $\epsilon=0.25$, Skill-SEC returns $S_{\mathrm{final}}=S_i$ when the two windows differ by at most one failure.
Each window contains equal numbers of matching and exploration tasks, while the observed failure rates also depend on the difficulty of the selected tasks.
Exhaustion of $\mathcal{U}$ likewise triggers termination with $S_{\mathrm{final}} = S_i$.

\begin{table*}[t!]
  \centering
  \caption{Test performance and evolution cost across four benchmarks and five backbones. Bold indicates the best value in each column for each backbone, including ties.}
  \label{tab:main_results}
  \resizebox{\textwidth}{!}{%
  \begin{tabular}{llcccccccccc}
    \toprule
    \multirow{2}{*}{\textbf{Model}} & \multirow{2}{*}{\textbf{Method}} & \multicolumn{2}{c}{\textbf{SpreadsheetBench}} & \multicolumn{2}{c}{\textbf{DocVQA}} & \multicolumn{2}{c}{\textbf{OfficeQA}} & \multicolumn{2}{c}{\textbf{SearchQA}} & \multicolumn{2}{c}{\textbf{Average}} \\
    \cmidrule(lr){3-4} \cmidrule(lr){5-6} \cmidrule(lr){7-8} \cmidrule(lr){9-10} \cmidrule(lr){11-12}
    & & \textbf{Evol.\ (M)} & \textbf{Score} & \textbf{Evol.\ (M)} & \textbf{Acc} & \textbf{Evol.\ (M)} & \textbf{Acc} & \textbf{Evol.\ (M)} & \textbf{EM} & \textbf{Evol.\ (M)} & \textbf{Perf.} \\
    \midrule
    \multirow{5}{*}{GLM-5.3-Flash}
      & No Skill & --- & 0.4413 & --- & 0.8503 & --- & 0.4324 & --- & 0.7721 & --- & 0.6240 \\
      & Init Skill & --- & 0.4698 & --- & 0.9064 & --- & 0.4189 & --- & 0.7757 & --- & 0.6427 \\
      & SkillOpt & 10.209 & 0.7438 & 7.794 & 0.9305 & 36.043 & 0.5473 & 37.480 & \textbf{0.8257} & 22.882 & 0.7618 \\
      & SkillOpt-Lite & 13.957 & 0.7189 & 5.855 & 0.9332 & 23.993 & 0.4932 & 6.106 & 0.8107 & 12.478 & 0.7390 \\
      & \cellcolor{oursrow}\textbf{Skill-SEC} & \cellcolor{oursrow}\textbf{0.234} & \cellcolor{oursrow}\textbf{0.7544} & \cellcolor{oursrow}\textbf{0.105} & \cellcolor{oursrow}\textbf{0.9358} & \cellcolor{oursrow}\textbf{2.040} & \cellcolor{oursrow}\textbf{0.5608} & \cellcolor{oursrow}\textbf{0.027} & \cellcolor{oursrow}0.8221 & \cellcolor{oursrow}\textbf{0.602} & \cellcolor{oursrow}\textbf{0.7683} \\
    \midrule
    \multirow{5}{*}{\shortstack[l]{DeepSeek-Flash-\\v4.1-1017}}
      & No Skill & --- & 0.4555 & --- & 0.7273 & --- & 0.4797 & --- & 0.7571 & --- & 0.6049 \\
      & Init Skill & --- & 0.4662 & --- & 0.8182 & --- & 0.5338 & --- & 0.7579 & --- & 0.6440 \\
      & SkillOpt & 16.378 & 0.7651 & 4.134 & 0.8824 & 60.554 & 0.6757 & 42.354 & \textbf{0.8421} & 30.855 & 0.7913 \\
      & SkillOpt-Lite & 12.582 & 0.7580 & 4.160 & 0.8904 & 49.426 & 0.6689 & 21.304 & 0.8257 & 21.868 & 0.7858 \\
      & \cellcolor{oursrow}\textbf{Skill-SEC} & \cellcolor{oursrow}\textbf{0.315} & \cellcolor{oursrow}\textbf{0.7687} & \cellcolor{oursrow}\textbf{0.070} & \cellcolor{oursrow}\textbf{0.8930} & \cellcolor{oursrow}\textbf{5.587} & \cellcolor{oursrow}\textbf{0.6824} & \cellcolor{oursrow}\textbf{0.446} & \cellcolor{oursrow}0.8236 & \cellcolor{oursrow}\textbf{1.605} & \cellcolor{oursrow}\textbf{0.7919} \\
    \midrule
    \multirow{5}{*}{GPT-6-Luna}
      & No Skill & --- & 0.3950 & --- & 0.5882 & --- & 0.2365 & --- & 0.6743 & --- & 0.4735 \\
      & Init Skill & --- & 0.3737 & --- & 0.7193 & --- & 0.2770 & --- & 0.6929 & --- & 0.5157 \\
      & SkillOpt & 29.517 & 0.5979 & 6.075 & \textbf{0.8449} & 41.932 & 0.5541 & 19.906 & \textbf{0.7550} & 24.358 & \textbf{0.6880} \\
      & SkillOpt-Lite & 6.179 & \textbf{0.6548} & 5.576 & 0.8342 & 34.777 & 0.4324 & 3.860 & 0.7057 & 12.598 & 0.6568 \\
      & \cellcolor{oursrow}\textbf{Skill-SEC} & \cellcolor{oursrow}\textbf{0.279} & \cellcolor{oursrow}0.5409 & \cellcolor{oursrow}\textbf{0.291} & \cellcolor{oursrow}\textbf{0.8449} & \cellcolor{oursrow}\textbf{5.563} & \cellcolor{oursrow}\textbf{0.5811} & \cellcolor{oursrow}\textbf{0.221} & \cellcolor{oursrow}0.7436 & \cellcolor{oursrow}\textbf{1.589} & \cellcolor{oursrow}0.6776 \\
    \midrule
    \multirow{5}{*}{Qwen3.8-Flash}
      & No Skill & --- & 0.5089 & --- & 0.9037 & --- & 0.5270 & --- & 0.7886 & --- & 0.6821 \\
      & Init Skill & --- & 0.4662 & --- & 0.9305 & --- & 0.5541 & --- & 0.7771 & --- & 0.6820 \\
      & SkillOpt & 12.333 & 0.7331 & 5.233 & 0.9358 & 77.366 & 0.5473 & 49.504 & 0.8271 & 36.109 & 0.7608 \\
      & SkillOpt-Lite & 10.004 & 0.7367 & 4.842 & \textbf{0.9385} & 66.939 & 0.5946 & 9.436 & 0.8143 & 22.805 & 0.7710 \\
      & \cellcolor{oursrow}\textbf{Skill-SEC} & \cellcolor{oursrow}\textbf{0.904} & \cellcolor{oursrow}\textbf{0.7616} & \cellcolor{oursrow}\textbf{0.189} & \cellcolor{oursrow}\textbf{0.9385} & \cellcolor{oursrow}\textbf{4.760} & \cellcolor{oursrow}\textbf{0.6419} & \cellcolor{oursrow}\textbf{0.247} & \cellcolor{oursrow}\textbf{0.8379} & \cellcolor{oursrow}\textbf{1.525} & \cellcolor{oursrow}\textbf{0.7950} \\
    \midrule
    \multirow{5}{*}{Qwen3.8-Max}
      & No Skill & --- & 0.6584 & --- & 0.9492 & --- & 0.3243 & --- & 0.8121 & --- & 0.6860 \\
      & Init Skill & --- & 0.5338 & --- & 0.9519 & --- & 0.3919 & --- & 0.8200 & --- & 0.6744 \\
      & SkillOpt & 12.054 & 0.7758 & 4.274 & 0.9465 & 33.553 & 0.5946 & 40.702 & 0.8529 & 22.646 & 0.7925 \\
      & SkillOpt-Lite & 9.229 & 0.8043 & 3.579 & 0.9519 & 45.644 & 0.6284 & 9.187 & 0.8571 & 16.910 & 0.8104 \\
      & \cellcolor{oursrow}\textbf{Skill-SEC} & \cellcolor{oursrow}\textbf{0.767} & \cellcolor{oursrow}\textbf{0.8185} & \cellcolor{oursrow}\textbf{0.215} & \cellcolor{oursrow}\textbf{0.9572} & \cellcolor{oursrow}\textbf{2.773} & \cellcolor{oursrow}\textbf{0.6486} & \cellcolor{oursrow}\textbf{0.251} & \cellcolor{oursrow}\textbf{0.8607} & \cellcolor{oursrow}\textbf{1.002} & \cellcolor{oursrow}\textbf{0.8213} \\
    \bottomrule
  \end{tabular}%
  }
\end{table*}

\section{Experiments}
\label{sec:experiments}

\subsection{Experimental Setup}
\label{sec:exp_setup}

\paragraph{Benchmarks and Metrics.}
We evaluate Skill-SEC across four benchmarks following the task interfaces and splits of SkillOpt~\cite{DBLP:journals/corr/abs-2605-23904} and SkillOpt-Lite~\cite{DBLP:journals/corr/abs-2607-03451}, covering multi-turn Python spreadsheet manipulation on SpreadsheetBench~\cite{DBLP:conf/nips/MaZZYZZLW024}, single-turn document image understanding on DocVQA~\cite{DBLP:conf/wacv/MathewKJ21}, multi-turn local document search and enterprise reasoning on OfficeQA~\cite{DBLP:journals/corr/abs-2603-08655}, and single-turn noisy-evidence question answering on SearchQA~\cite{DBLP:journals/corr/DunnSHGCC17}.
During evolution, training trajectories are drawn only from $D_{\mathrm{tr}}$, the validation split is accessed exclusively by SkillOpt and SkillOpt-Lite for candidate gating, and each method is evaluated under its frozen final Skill $S_{\mathrm{final}}$ on the disjoint held-out test split.
We measure test performance (\texttt{Perf.}) using execution accuracy (\texttt{Score}) on SpreadsheetBench, answer accuracy (\texttt{Acc}) on DocVQA and OfficeQA, and exact match (\texttt{EM}) on SearchQA.
On DocVQA, we count an answer as correct if its ANLS is at least $0.999$.
We report effective evolution cost $C_{\mathrm{total}}$ in millions of tokens (\texttt{Evol.\ (M)}).
\texttt{Pool (\%)} is the percentage of the training pool processed by termination, counting each task once.
Cross-benchmark averages weight all four benchmarks equally.

\paragraph{Models and Baselines.}
Experiments cover five foundation models, namely GLM-5.3-Flash, DeepSeek-Flash-v4.1-1017, GPT-6-Luna, Qwen3.8-Flash, and Qwen3.8-Max.
Within each model block, all compared methods run the same backbone model for both task execution and Skill optimization under the same configuration, sharing the same initial Skill $S_0$, execution harness, and evaluator.
We compare Skill-SEC against two static baselines, No Skill ($S = \varnothing$) and Init Skill ($S_0$), together with two iterative evolution baselines following their published protocols, namely multi-epoch validation-gated SkillOpt~\cite{DBLP:journals/corr/abs-2605-23904} and ten-batch file-system trajectory optimizer SkillOpt-Lite~\cite{DBLP:journals/corr/abs-2607-03451}.

\paragraph{Implementation Details.}
For the offline index in Eq.~\eqref{eq:selection_components}, task similarity combines character $n$-gram TF-IDF cosine similarity (weight $0.7$) and structural-tag Jaccard overlap (weight $0.3$).
Each review considers up to four tasks (two retrieval slots and two uniform draws) and retains up to three deduplicated hypotheses ranked by their best supporting-task score $s_1$ in Eq.~\eqref{eq:selection_score}.
For execution and prompt hygiene, Skill-SEC permits at most one empty-Skill diagnostic rollout per initial failure, omits ground-truth answer blocks from Skill-editing prompts, and logs one post-edit source-task re-evaluation.
Across all benchmarks and models, Skill-SEC fixes default convergence parameters to window size $k = 4$ and discrepancy tolerance $\epsilon = 0.25$ without per-benchmark tuning.
For each method, we sum prompt and completion tokens for training rollouts, on-demand review, diagnosis, Skill updates, post-edit rechecks, and any validation calls used to evaluate candidate Skills.
This total includes calls for failed tasks and rejected candidate updates.
When an infrastructure failure triggers a retry, we count only the final attempt whose result the run uses.
We account for held-out test calls separately from evolution.

\subsection{Main Results}
\label{sec:exp_main}

\paragraph{Overall Performance and Efficiency.}
Table~\ref{tab:main_results} summarizes held-out test performance and effective evolution token expenditure across four benchmarks and five foundation models.
Across every backbone, Skill evolution lifts four-benchmark average performance by $11.29$ to $20.41$ percentage points over No Skill and $11.30$ to $16.19$ percentage points over static Init Skill ($S_0$).
Against the multi-epoch baselines, Skill-SEC achieves comparable overall performance while lowering four-benchmark mean evolution cost by $15.3\times$ to $38.0\times$ relative to SkillOpt and $7.9\times$ to $20.7\times$ relative to SkillOpt-Lite.
Skill-SEC ranks first or joint first on sixteen of twenty benchmark--model pairs and achieves the highest four-benchmark average on four of five models (trailing SkillOpt on GPT-6-Luna by $1.04$ percentage points at $15.3\times$ lower cost), cutting evolution token consumption by median factors of $35.7\times$ against SkillOpt and $20.7\times$ against SkillOpt-Lite.

\begin{table*}[t!]
  \centering
  \small
  \caption{Window resets and full-pool continuation on Qwen3.8-Flash. Full-Pool Continue resumes from the Full Skill-SEC stopping point and processes the remaining training tasks. $\Delta$ and \texttt{+Evol.} give the change in test performance and the additional evolution cost incurred after that point.}
  \label{tab:stopping_ablation}
  \label{tab:window_reset}
  \label{tab:cross_bench_continuation}
  \resizebox{\textwidth}{!}{%
  \begin{tabular}{lccccccccc}
    \toprule
    \multirow{2}{*}{\textbf{Benchmark}} & \multicolumn{3}{c}{\textbf{w/o Window Reset}} & \multicolumn{3}{c}{\textbf{Full Skill-SEC (Stop)}} & \multicolumn{3}{c}{\textbf{Full-Pool Continue}} \\
    \cmidrule(lr){2-4} \cmidrule(lr){5-7} \cmidrule(lr){8-10}
    & \textbf{Pool (\%)} & \textbf{Perf.\ (\%)} & \textbf{Evol.\ (M)} & \textbf{Pool (\%)} & \textbf{Perf.\ (\%)} & \textbf{Evol.\ (M)} & \textbf{Perf.\ (\%)} & \textbf{$\Delta$ (pp)} & \textbf{+Evol.\ (M)} \\
    \midrule
    SpreadsheetBench & 33.8 & 75.09 & 0.4678 & \cellcolor{oursrow}68.8 & \cellcolor{oursrow}76.16 & \cellcolor{oursrow}0.9041 & \textbf{76.87} & $+0.71$ & $+0.4407$ \\
    DocVQA & 24.3 & 92.51 & 0.0973 & \cellcolor{oursrow}41.1 & \cellcolor{oursrow}\textbf{93.85} & \cellcolor{oursrow}0.1889 & \textbf{93.85} & $0.00$ & $+0.3087$ \\
    OfficeQA & 42.9 & \textbf{64.19} & 4.6517 & \cellcolor{oursrow}46.9 & \cellcolor{oursrow}\textbf{64.19} & \cellcolor{oursrow}4.7603 & 61.49 & $-2.70$ & $+3.5739$ \\
    SearchQA & 3.5 & 83.57 & 0.0942 & \cellcolor{oursrow}9.5 & \cellcolor{oursrow}\textbf{83.79} & \cellcolor{oursrow}0.2468 & 83.29 & $-0.50$ & $+1.9637$ \\
    \midrule
    \textbf{Average} & 26.1 & 78.84 & 1.3278 & \cellcolor{oursrow}41.6 & \cellcolor{oursrow}\textbf{79.50} & \cellcolor{oursrow}1.5250 & 78.88 & $-0.62$ & $+1.5718$ \\
    \bottomrule
  \end{tabular}%
  }
\end{table*}

\paragraph{Generalization Across Domains and Backbones.}
Analyzing the results across task domains reveals that static $S_0$ degrades five-model mean accuracy on tool-intensive SpreadsheetBench ($-2.99$ percentage points relative to No Skill, including $-12.46$ points on Qwen3.8-Max) and occasionally on OfficeQA when hand-crafted instructions conflict with execution conventions.
Skill-SEC repairs these mismatches directly from execution feedback, boosting five-model mean performance over No Skill by $+23.70$ points on SpreadsheetBench and $+22.30$ points on OfficeQA, where it ranks best across all five backbones with an average $+3.92$-point margin over SkillOpt.
On large-pool DocVQA and noisy SearchQA, Skill-SEC reaches the highest five-model mean on DocVQA and stays within $0.30$ percentage points of SkillOpt on SearchQA while compressing evolution tokens by $13.6\times$--$105.8\times$ on SpreadsheetBench and more than $90\times$ across every model relative to SkillOpt on SearchQA, confirming strong cross-domain generality.
Across model families and capability tiers, gains remain consistent without backbone-specific tuning, elevating lower-baseline models such as GPT-6-Luna and DeepSeek-Flash-v4.1-1017 by $+20.41$ and $+18.70$ points on average while also lifting stronger models like Qwen3.8-Max by $+13.53$ points at $22.6\times$ lower cost than SkillOpt.
Taken together, these trends verify that Skill-SEC is both domain-general and backbone-agnostic in trading redundant sweeps for targeted adaptation.

\begin{table}[t!]
  \centering
  \small
  \caption{Ablations of task selection and Skill revision on DocVQA. In the upper block, each variant stops at empirical convergence. In the lower block, each selection strategy processes the same number of training tasks as Full Skill-SEC on the same backbone.}
  \label{tab:selection_ablation}
  \label{tab:component_ablation}
  \setlength{\tabcolsep}{4.5pt}
  \resizebox{\columnwidth}{!}{%
  \begin{tabular}{lcccc}
    \toprule
    \multirow{2}{*}{\textbf{Variant}} & \multicolumn{2}{c}{\textbf{GLM-5.3-Flash}} & \multicolumn{2}{c}{\textbf{Qwen3.8-Flash}} \\
    \cmidrule(lr){2-3} \cmidrule(lr){4-5}
    & \textbf{Acc (\%)} & \textbf{Evol.\ (M)} & \textbf{Acc (\%)} & \textbf{Evol.\ (M)} \\
    \midrule
    \multicolumn{5}{l}{\textit{Empirical convergence termination}} \\
    \rowcolor{oursrow}
    Full Skill-SEC & \textbf{93.58} & 0.1054 & \textbf{93.85} & 0.1889 \\
    Uniform selection & 92.78 & 0.2030 & 91.98 & 0.1029 \\
    w/o on-demand review & 93.32 & 0.2357 & 92.51 & 0.0539 \\
    Failure-only update & 92.51 & 0.0513 & 92.51 & 0.0960 \\
    \midrule
    \multicolumn{5}{l}{\textit{Fixed task budget matching Full Skill-SEC horizon ($15.9\%$ / $41.1\%$ pool)}} \\
    Exploration-only & 90.64 & 0.0810 & 93.05 & 0.1773 \\
    Matching-only & 93.32 & 0.1134 & 93.32 & 0.2058 \\
    \bottomrule
  \end{tabular}%
  }
\end{table}

\subsection{Ablation Study}
\label{sec:exp_ablation}
\label{sec:exp_component_ablation}
\label{sec:exp_mechanism_ablation}
\label{sec:exp_stop_sensitivity}

We examine window resets and full-pool continuation (Table~\ref{tab:stopping_ablation}), task selection and revision (Table~\ref{tab:selection_ablation}), and sensitivity to window size (Table~\ref{tab:window_sensitivity}).

\paragraph{Skill-Conditioned Selection and Alternating Search.}
Under empirical convergence on DocVQA (Table~\ref{tab:selection_ablation}, top), replacing Skill-conditioned selection with uniform draws (\texttt{Uniform selection}) or disabling on-demand hypothesis filtering (\texttt{w/o on-demand review}) degrades performance across both backbones, lowering Qwen3.8-Flash accuracy by $1.87$ and $1.34$ percentage points via premature convergence on sparse failures while raising GLM-5.3-Flash token cost by $1.93\times$ and $2.24\times$.
Under a fixed task budget matched to Full Skill-SEC's horizon (Table~\ref{tab:selection_ablation}, bottom), pure uniform exploration (\texttt{Exploration-only}) trails Full Skill-SEC by $2.94$ points on GLM-5.3-Flash and $0.80$ points on Qwen3.8-Flash.
On GLM-5.3-Flash, \texttt{Matching-only} uses $7.6\%$ more evolution tokens than Full Skill-SEC and scores $0.26$ points lower.
On Qwen3.8-Flash, it uses $8.9\%$ more evolution tokens and scores $0.53$ points lower.
These comparisons establish that Skill-conditioned scoring, hypothesis filtering, and alternating exploration with targeted matching work jointly to direct rollouts toward falsifiable weaknesses without collapsing into redundant probing.

\begin{table}[t!]
  \centering
  \footnotesize
  \caption{Window-size sensitivity on DocVQA (GLM-5.3-Flash).}
  \label{tab:window_sensitivity}
  \label{tab:docvqa_stop_sensitivity}
  \setlength{\tabcolsep}{8.5pt}
  \begin{tabular}{lccc}
    \toprule
    \textbf{Stopping Setting} & \textbf{Pool (\%)} & \textbf{Acc (\%)} & \textbf{Evol.\ (M)} \\
    \midrule
    \rowcolor{oursrow}
    $k = 4$ (default) & 15.9 & 93.58 & \textbf{0.1054} \\
    $k = 8$ & 23.4 & 93.58 & 0.1508 \\
    $k = 12$ & 60.7 & \textbf{93.85} & 0.4129 \\
    No stopping (Full pool) & 100.0 & 93.58 & 0.7599 \\
    \bottomrule
  \end{tabular}
\end{table}

\begin{table*}[t!]
  \centering
  \caption{Evolution dynamics and token use on Qwen3.8-Flash. Paired counts give reviewer calls and retained hypotheses, then first-attempt failures and applied Skill edits. $\Delta_{\mathrm{err}}$ is the absolute difference in failure rates between the final two windows. Percentages in parentheses give each stage's share of evolution tokens.}
  \label{tab:evolution_dynamics}
  \resizebox{\textwidth}{!}{%
  \begin{tabular}{lcccccccc}
    \toprule
    \multirow{2}{*}{\textbf{Benchmark}} & \multicolumn{4}{c}{\textbf{Evolution Dynamics}} & \multicolumn{4}{c}{\textbf{Token Breakdown ($C_{\mathrm{total}}$)}} \\
    \cmidrule(lr){2-5} \cmidrule(lr){6-9}
    & \textbf{Pool (\%)} & \textbf{\shortstack{Reviews /\\Hyps}} & \textbf{\shortstack{Fails /\\Edits}} & \textbf{$\Delta_{\mathrm{err}}$} & \textbf{\shortstack{Rollout \&\\Recheck (k)}} & \textbf{Diag.\ \& Update (k)} & \textbf{\shortstack{On-Demand\\Review (k)}} & \textbf{Evol.\ (M)} \\
    \midrule
    SpreadsheetBench & 68.8 & 12 / 29 & 18 / 15 & 0.25 & 405.7 (44.9\%) & 433.8 (48.0\%) & 64.6 (7.1\%) & 0.904 \\
    DocVQA & 41.1 & 10 / 30 & 3 / 3 & 0.00 & 131.5 (69.6\%) & 27.6 (14.6\%) & 29.8 (15.8\%) & 0.189 \\
    OfficeQA & 46.9 & 9 / 27 & 16 / 10 & 0.00 & 3126.3 (65.7\%) & 1587.0 (33.3\%) & 47.0 (1.0\%) & 4.760 \\
    SearchQA & 9.5 & 13 / 34 & 11 / 10 & 0.00 & 91.6 (37.1\%) & 78.2 (31.7\%) & 77.0 (31.2\%) & 0.247 \\
    \bottomrule
  \end{tabular}%
  }
\end{table*}

\paragraph{Contrastive Execution Diagnosis.}
Disabling empty-Skill diagnostic rollouts and editing directly from raw failure traces under the same atomic edit constraints (\texttt{Failure-only update} in Table~\ref{tab:selection_ablation}) reduces evolution tokens but lowers test accuracy on both backbones by $1.07$ percentage points on GLM-5.3-Flash and $1.34$ points on Qwen3.8-Flash.
Comparing the original failure with a verified empty-Skill execution on the same task helps the editor identify steps worth revising.

\paragraph{Window Reset and Convergence Termination.}
Across all four benchmarks on Qwen3.8-Flash (Table~\ref{tab:stopping_ablation}), omitting post-edit window resets (\texttt{w/o Window Reset}) lets stale pre-edit observations trigger premature termination after inspecting only $26.1\%$ of the training pool on average compared to $41.6\%$ under Full Skill-SEC, reducing four-benchmark mean performance by $0.66$ percentage points (most notably $-1.34$ points on DocVQA and $-1.07$ points on SpreadsheetBench).
Continuing from the Full Skill-SEC stopping point to pool exhaustion (\texttt{Full-Pool Continue}) raised SpreadsheetBench performance by $0.71$ percentage points, left DocVQA unchanged, and lowered performance by $2.70$ points on OfficeQA and $0.50$ points on SearchQA.
Continuation consumed additional tokens on every benchmark, bringing mean evolution cost to $2.03\times$ its value at the stopping point while mean test performance fell by $0.62$ percentage points.

\begin{figure}[t!]
  \centering
  \includegraphics[width=\columnwidth]{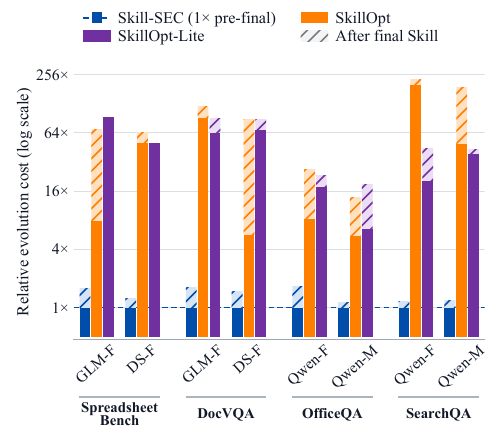}
  \caption{Evolution cost across eight benchmark--model pairs (DS = DeepSeek, F = Flash, M = Max). Solid segments show cumulative cost through the step that produced each method's final Skill, and hatched segments show subsequent cost. Costs are relative to Skill-SEC's solid segment within each pair (dashed $1\times$ line).}
  \label{fig:cost_analysis}
\end{figure}

\paragraph{Sensitivity to Window Length $k$.}
On DocVQA with GLM-5.3-Flash (Table~\ref{tab:window_sensitivity}), Skill-SEC processes $15.9\%$ of the training pool at the default window size ($k = 4$).
At $k=8$, it processes $23.4\%$ of the pool and reaches the same accuracy at $1.43\times$ the default evolution cost.
At $k=12$, it processes $60.7\%$ of the pool and gains $0.27$ percentage points in accuracy at $3.92\times$ the default cost.
Processing the full pool matches accuracy at $k=4$ and costs $7.21\times$ as much, leaving $k=4$ the cheapest setting tested.

\subsection{Evolution Dynamics}
\label{sec:exp_analysis}

\paragraph{Task Selection and Repair History.}
We reconstructed the repair patterns available before each of the 160 fresh tasks selected in the four Qwen3.8-Flash runs.
Among tasks chosen by matching whose inputs satisfied a recorded repair pattern, $35\%$ still failed on the first attempt.
Exploration led to six Skill edits on tasks that matched no recorded pattern, four before the first pattern was recorded and two after a repair history was already available.
The later edits on SpreadsheetBench and SearchQA each added a new pattern.

\paragraph{Execution Dynamics and Token Breakdown.}
Across the four runs in Table~\ref{tab:evolution_dynamics}, 38 of 48 first-attempt failures led to Skill edits.
Skill-SEC reaches empirical stability after inspecting $9.5\%$ of SearchQA, $41.1\%$ of DocVQA, $46.9\%$ of OfficeQA, and $68.8\%$ of SpreadsheetBench.
The final two windows have identical failure rates on the first three benchmarks and differ by $0.25$ on SpreadsheetBench.
Each OfficeQA window still had a $75\%$ failure rate, while every task passed in both SearchQA windows.
Task rollouts, rechecks, diagnosis, and updates account for $68.8\%$--$99.0\%$ of evolution tokens, while on-demand review uses $29.8$k--$77.0$k tokens, from $1.0\%$ of the total on OfficeQA to $31.2\%$ on SearchQA.
OfficeQA and SearchQA each applied ten Skill edits, yet OfficeQA spent $3.126$M tokens on rollouts and rechecks compared with $0.092$M on SearchQA.
Across initial attempts and post-edit rechecks, 33 OfficeQA executions with local document search took 215 model turns.
Each of the 48 SearchQA executions took one turn with the supplied evidence.

\paragraph{Cost of Producing the Final Skill.}
Across the eight benchmark--model pairs in Figure~\ref{fig:cost_analysis}, SkillOpt and SkillOpt-Lite used $5.6$ to $202.3$ times as many evolution tokens as Skill-SEC to produce their final Skills.
On SpreadsheetBench, the ratios for SkillOpt-Lite were $94.3\times$ on GLM-5.3-Flash and $50.0\times$ on DeepSeek-Flash, with no further evolution cost on either backbone.
On the same benchmark with GLM-5.3-Flash, SkillOpt spent $88.4\%$ of its evolution tokens after producing its final Skill.

\section{Conclusion}
\label{sec:conclusion}

Skill evolution spends tokens on covered tasks and low-yield edits.
Skill-SEC selects tasks using the current Skill and repair history, stopping when adjacent windows under that Skill show stable failure rates.
Across the 20 benchmark--model pairs, the median baseline-to-Skill-SEC evolution token ratios were $35.7\times$ for SkillOpt and $20.7\times$ for SkillOpt-Lite.
At equal task budgets on DocVQA, alternating matching and exploration outscored either alone.
In the four Qwen3.8-Flash runs, matching found failures on tasks that fit recorded patterns, while exploration led to edits on tasks outside those patterns.
Retaining pre-edit outcomes in the stopping windows led to earlier stops and lowered the four-benchmark mean test score by $0.66$ percentage points.
Full-pool continuation improved Qwen3.8-Flash scores only on SpreadsheetBench.
Continuation roughly doubled mean evolution cost.
The mean test score fell by $0.62$ percentage points.
With ten edits each, OfficeQA used about $34\times$ as many rollout and recheck tokens as SearchQA.
Each SearchQA execution took a single model turn.
Instruction length and tool use may help predict the number of tokens needed for a rollout.

{
    \small
    \bibliographystyle{ieeenat_fullname}
    \bibliography{main}
}

\end{document}